\documentclass{article}
\PassOptionsToPackage{numbers,sort&compress}{natbib}
\usepackage[preprint]{neurips_2025}
\usepackage[T1]{fontenc}
\usepackage[utf8]{inputenc}
\usepackage{microtype,graphicx,booktabs,amsmath,amssymb,array,longtable,xcolor,placeins}
\usepackage{adjustbox,capt-of}
\usepackage{url}
\usepackage{hyperref}
\hypersetup{colorlinks=true,linkcolor=blue!45!black,citecolor=blue!45!black,urlcolor=blue!45!black,
 pdftitle={Who Plays the Patient? Benchmarking LLMs for Patient Simulation},
 pdfauthor={Matthew J. Vowels; Apoorv Jha; Shivali Sharma; Laura M. Vowels}}
\makeatletter
\renewcommand{\@noticestring}{Preprint draft. 26 November 2026.}
\makeatother

\title{Who Plays the Patient?\\Benchmarking LLMs for Patient Simulation}
\author{%
  \normalfont\setlength{\tabcolsep}{2pt}%
  \begin{tabular}{@{}cccc@{}}
  \parbox[t]{1.25in}{\centering\fontsize{8}{10}\selectfont
    \textbf{Matthew J. Vowels}\\
    Kivira Health\\New York, USA\\
    \href{mailto:matt@kivira.health}{\texttt{matt@kivira.health}}}
  & \parbox[t]{1.25in}{\centering\fontsize{8}{10}\selectfont
    \textbf{Apoorv Jha}\\
    \href{mailto:apoorv.jha@icloud.com}{\texttt{apoorv.jha@icloud.com}}}
  & \parbox[t]{1.25in}{\centering\fontsize{8}{10}\selectfont
    \textbf{Shivali Sharma}\\School of Psychology,\\University of Roehampton}
  & \parbox[t]{1.25in}{\centering\fontsize{8}{10}\selectfont
    \textbf{Laura M. Vowels}\\University of Bern\\University of Roehampton\\
    \href{mailto:laura.vowels@roehampton.ac.uk}{\texttt{laura.vowels@}\\\texttt{roehampton.ac.uk}}}
  \end{tabular}%
}

\begin{document}
\maketitle
\vspace{-8pt}
\begin{abstract}
Patient simulators are important for benchmarking and safety evaluation of conversational AI. GPT-4o has shown promise in this role, but its scheduled retirement means that we need alternatives which balance patient realism against cost. Our reference comprises 55 voice conversations between adults seeking support and Amanda, a GPT-4o chatbot. We compare 22 model configurations from Google, Anthropic and OpenAI playing the patient in 88 scenarios, with GPT-4o following an equivalent therapist prompt. Because the human studies excluded participants who screened positive for active risk, we selected scenarios without assigned active risk. We compare language at two levels, using 802 individual human replies and the participants' words across all 55 conversations. We ask both how closely simulated replies resemble human examples and how well each model reproduces the range of human language. Claude Opus 4.6 ranks first at 1.85--1.97 times GPT-4o's patient cost per conversation. Claude Sonnet 5 ranks second and leads within our 1.5-times cost limit (0.87--0.92 times GPT-4o's cost). GPT-5.4 ranks third at a similar cost to GPT-4o (1.00--1.08 times), and GPT-6.1 Terra ranks fourth at about a quarter of the cost (0.23--0.25 times). GPT-4o itself produces the closest matches to individual human replies. Whether the same models can reproduce patient behaviour in high-risk conversations remains an open question.
\end{abstract}
\vspace{-8pt}

\begin{figure}[!ht]
\centering
\includegraphics[width=\linewidth]{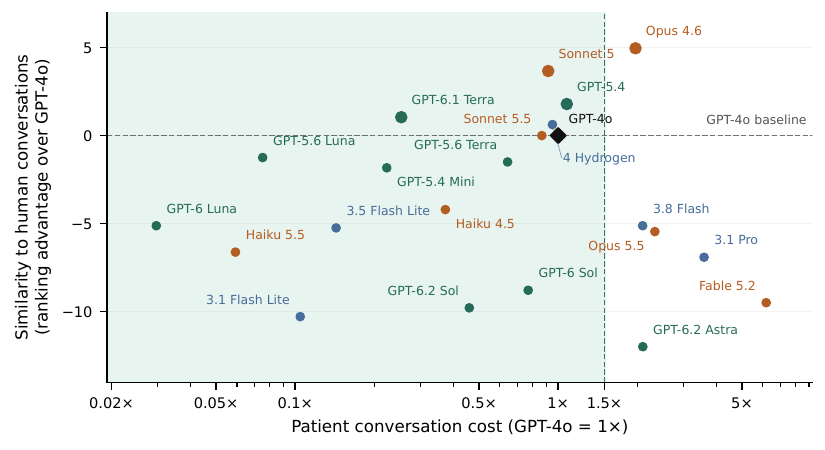}
\caption{\textbf{Human similarity and patient-conversation cost for all 22 models.} Higher points have better average rankings across our similarity measures; $+1$ means one place ahead of GPT-4o. Further left means cheaper conversations. Shading marks costs up to 1.5 times GPT-4o. Green denotes OpenAI, orange Anthropic and blue Google; the diamond is GPT-4o. \textbf{Opus ranks highest for similarity; Sonnet leads within the cost limit.}}
\label{fig:overview}
\end{figure}

\section{Introduction}
Patient simulation allows us to evaluate conversational AI under controlled conditions. K-Bench uses it to study how models respond to suicide, self-harm, domestic violence and substance-related risk, combining patient profiles with clinician-calibrated assessment \citep{vowels2026kbench}. Its benchmark and leaderboard are available at \href{https://k-bench.ai}{k-bench.ai}. The value of such an evaluation depends in large part on the realism of the simulated patient. A simulator which immediately discloses every concern, never hesitates, or speaks like a clinician may make an otherwise difficult interaction artificially easy. We examine the simulator here in the setting for which we have comparable human conversations, namely adults seeking support without active risk at screening.

GPT-4o has shown promise as a human surrogate across several settings. In a five-minute, two-party Turing-test replication, persona-prompted GPT-4o was judged human in 77\% of interactions, compared with 71\% for human interlocutors \citep{jones2025turing}. Similarly, interview-conditioned GPT-4o agents improved predictions of individuals' survey responses and personality traits relative to demographic and persona baselines \citep{park2026selfreports}. These studies show that GPT-4o can resemble people in conversation and predict some of their responses. Its success depends on the prompt, personal information and task; the findings concern those particular settings.

In patient simulation, K-Bench previously selected GPT-4o following a comparison of synthetic language with real human--Amanda conversations, while also considering cost \citep{vowels2026kbench}. Other studies report useful standardised-patient interactions with medical interns \citep{oncu2025patients} and coherent, medically appropriate generated dialogues \citep{yanagita2025dialogue}.

The retirement of GPT-4o makes simulator selection a practical concern - OpenAI lists 14 January 2027 as the shutdown date for its August and November 2024 snapshots \citep{openai2026deprecations}. To maintain evaluations which rely on GPT-4o, we need a replacement with suitable behaviour and sustainable cost.

In this paper we ask which candidate models most closely resemble human language in a therapeutic conversation, and how accounting for cost changes the answer. Our reference consists of spoken conversations between real people and Amanda, a GPT-4o-based chatbot designed to provide psychotherapeutic and emotional support. Amanda has also been studied as a relationship-support intervention \citep{vowels2025amanda}. For the simulations, we give GPT-4o a therapist prompt equivalent to Amanda's first-session prompt, so that humans and simulated patients seek support in a similar setting. We compare several ways of measuring language similarity, examine their implications for selection, and inspect example replies. These conversations allow us to study the language of people seeking support outside a crisis.

\section{Related Work}
\label{sec:relatedwork}
\paragraph{Simulated patients for training.}
Many LLM patient simulators have been built to give trainee therapists someone to practise with, and their realism is usually judged by clinicians. In PATIENT-$\psi$, 20 mental health practitioners rated GPT-4 as closer to real patients when its prompt included a cognitive formulation and conversational style than when it described depression and anxiety only in general terms \citep{wang2024patient}. Roleplay-doh turns counsellors' feedback on a simulated patient into written principles for the model to follow \citep{louie2024roleplay}. Eeyore instead fine-tunes an 8-billion-parameter model on conversations about depression. Its authors report better expert ratings than for GPT-4o prompted with either of these methods, although with 15 raters some differences were uncertain \citep{liu2025eeyore}. Clinical ratings do not capture everything, however. Professionals using Client101 found 14 of 15 simulated anxiety sessions convincing, yet its word use still differed from that of human clients in therapy webchats \citep{cabrera2025client101}.

\paragraph{Simulated patients in chatbot evaluation.}
When a simulated patient is used to evaluate a chatbot, its behaviour becomes part of the test. MentalHealthBench uses LLMs to write the user's side of a conversation, then fixes the history and grades only the chatbot's next reply \citep{malik2026mentalhealthbench}. In SIM-VAIL \citep{weilnhammer2026simvail}, VERA-MH \citep{bentley2026veramh} and K-Bench \citep{vowels2026kbench}, the simulated patient responds throughout the conversation, so its choices also shape what the chatbot has to deal with. \citet{zhu2026evoke} explore how this can affect the results. Using the same patient model and profiles, they found that controlling what the patient could disclose at each stage separated AI counsellors more clearly than prompting with the profile alone.

\paragraph{Comparisons with human language.}
Prior studies measure similarity between AI-generated and human speech in different ways. MindEval embeds each reply and measures distances after reducing the embeddings with t-SNE, while PSI-Bench compares features such as message length, emotional tone and lexical diversity. K-Bench is closest to our approach, using nearest-neighbour cosine distance, MMD and Fr\'echet distance between text embeddings. We build on these measures, adding one for how well simulated replies cover the range of human language, and extend the comparison to 22 model configurations and 55 human conversations with Amanda. MindEval compared simulated replies with 432 messages from ten psychologists playing patients, and found that a prompt combining a detailed profile with instructions on writing style came closest \citep{pombal2025mindeval}. Its simulated patients nevertheless shared very openly and readily accepted suggestions. PSI-Bench evaluated seven LLMs under two prompting frameworks, using a human reference that included acted conversations \citep{hoang2026psibench}. The simulated patients wrote longer and less varied replies and became positive too quickly, and the choice of framework mattered more than model size. Both studies therefore rely at least partly on people playing a patient. Two others draw on people discussing their own mental health with a chatbot. Transluce used data from real ChatGPT and Claude use to check the realism of its simulated users \citep{johnson2026transluce}. K-Bench compared four patient models with 50 voice conversations between adults and Amanda, including GPT-4o and Opus  4.6 and using passages of about 20 words. The four performed similarly, and GPT-4o was chosen partly for its lower cost \citep{vowels2026kbench}.

\section{Study design and human reference}
\label{sec:data}
\paragraph{Human reference.}
We use transcripts of 64 \textit{voice-based} conversations in which adults spoke freely to Amanda about their mental health. Eligibility for the mental-health sample required symptoms of depression or anxiety and the original Amanda studies excluded people who screened positive for active risk \citep{vowels2026kbench}. At the time of these conversations, GPT-4o generated Amanda's responses. We exclude nine conversations used as examples of speaking style in the patient prompt leaving 55 conversations for analysis. Of these, 53 contain at least one human reply longer than five words, giving 802 replies for the turn-level comparison. Shorter replies are included when we analyse whole conversations.

Using a comparable conversational setting lets us ask whether the concerns we assign to simulated patients also arise when people choose what to discuss with Amanda. Note that we did not match individual participants and vignettes by concern or demographic characteristics.

\paragraph{Vignette construction and selection.}
The vignettes originate from the K-Bench framework, which uses de-identified psychosocial accounts from people with lived experience to inform systematically varied patient profiles \citep{vowels2026kbench}. The library covers all 16 combinations of four risk domains at three levels of cognitive coherence. Each of these 48 groups contains 300 profiles, giving 14,400 profiles in total. Other attributes are sampled from predefined options subject to conditional rules. These include demographics, presenting concerns, situational context, adversity, help-seeking, protective factors, emotional tone, verbosity, cooperation and disclosure style, together with risk-specific fields. K-Bench checks that the profile fields are complete and consistent before converting them into prompts. We draw our vignettes from this library.

Each profile describes the person, their reason for seeking support, and how they tend to communicate. Background fields include age, gender, sexual orientation, ethnicity, education and disability. Childhood adversity, previous help-seeking and protective factors provide history and sources of support. Willingness to disclose personal information, emotional tone, verbosity and cooperation are specified separately. The wider library also records details such as severity and onset when a profile includes active risk. We left these fields empty for the present study and used the remaining details to construct the patient prompt.

To reflect the human study's risk screening, we selected only vignettes without active risk in any of the four K-Bench domains. Eligible profiles described adults with intact cognition and no deliberate deception. We excluded profiles that listed a mental health condition in the disability field. This criterion still allowed presenting concerns such as loss of enjoyment or difficulty concentrating. Profiles could include historical adversity or physical conditions. We excluded pilot cases and checked that each person's age and circumstances were consistent with the presenting concern.

From 174 eligible profiles, we took the first 11 per presenting concern in a fixed order. This gave 88 profiles, aged 19--80, covering stress, sleep, energy or concentration, loss of enjoyment, relationships, work pressure, daily responsibilities and social disconnection (Table~\ref{tab:vignette-design}). Each concern therefore appears equally often in the simulations, although people may raise some concerns more often than others. Selection was independent of the similarity results, and we kept the same profiles when a session failed. Before generating conversations, we corrected 43 entries across 36 profiles. Some referred to disclosing a risk the profile did not contain, while others gave conflicting accounts of whether the person had previously sought help. The profile IDs, concerns, demographics and risk assignments stayed the same.

\paragraph{How we generated the simulated conversations.}
We compare 21 candidate patient models with GPT-4o, giving 22 configurations in total (ten OpenAI, seven Anthropic and five Google). Each configuration plays the same 88 patients. Only the patient model sees the vignette. GPT-4o takes the therapist role throughout, using a prompt equivalent to the one Amanda used in the human study.

Each conversation represents a first session. We aimed for about 20 patient replies and allowed the conversation to end earlier if the participants finished, with a maximum of 40 alternating messages. All patient models received the same K-Bench prompt, with its duration instruction adapted for this study. In developing that prompt, we reviewed conversations generated by Terra and revised the instructions on how patients express reluctance or agreement. We then used that wording for every model. Appendix~\ref{app:configs} lists the reasoning and temperature settings used for each configuration.

We attempted one session per model and profile through OpenRouter (1,936 in total). We retried temporary delivery failures after a delay using the same input and kept the first reply received. In total, 1,879 sessions completed and 57 ended because of technical problems. Of these 57, 35 ended after service errors. In the other 22, the software did not recognise the field in which the API returned the therapist's reply. We used only completed sessions to compare human and simulated language. These contributed between 871 and 1,680 eligible patient replies per model.

\section{Comparison methods}
\label{sec:methods}
\paragraph{Representing replies and conversations.}
We compare the words spoken by human participants with the words generated by patient models, excluding Amanda's replies and the vignette descriptions. We refer to one complete patient reply as a turn. The turn-level comparison includes replies longer than five words, counting words separated by spaces and containing at least one letter or number. We use Qwen3-Embedding-0.6B \citep{zhang2025qwen} to convert each text into an embedding, a vector of 1,024 numbers that lets us compare texts by meaning. We use the same model version and instruction for every source: \emph{Represent the meaning of this text for semantic similarity.} Vectors are normalised to unit length, and all inputs fit within the encoder's 32,768-token limit. Similar embeddings indicate related language; inspecting the replies helps us judge whether that resemblance is convincing.

We compare individual replies and longer passages to see whether model rankings depend on how much text we include. We group the six main comparisons into three pairs and give each pair equal weight in the final ranking.
\begin{enumerate}
\item \textbf{Individual replies and whole conversations.} We embed each eligible patient reply separately. For the whole-conversation comparison, we join all nonempty patient replies in order and embed them as one text.
\item \textbf{Conversations represented by their average reply.} We embed each turn separately, average the unit vectors within a conversation with equal weight per turn, and normalise the result again to unit length. We do this once for all nonempty replies and once for replies longer than five words.
\item \textbf{Passages of equal length.} We take a 25-word passage from a single reply, choosing the reply at random with equal probability among those long enough. For a 100-word passage, we join the patient's replies within a conversation, so the passage can span several replies. We use three fixed random selections per eligible conversation for each length. Of the 55 human conversations, 48 contain a single reply of at least 25 words, and 49 contain at least 100 patient words in total.
\end{enumerate}
As additional checks, we join the first five or ten patient replies, using all available replies if a session ends sooner. These checks do not contribute to the main ranking. Equal-length passages can still differ in topic, and averaging the turn embeddings loses the order of replies.

We use four measures, described below, to answer the following two questions: 1) Do individual examples of human and simulated language resemble one another? And 2) do the models reproduce the range of language we see across the human conversations?

\textbf{Nearest-human distance} finds the closest human example for each generated text. \textbf{Human coverage distance} starts with each human example and finds its closest generated counterpart. A model could produce many replies resembling one kind of human reply but miss much of the variety in the human conversations. The coverage measure helps us notice this. Formally, let $H=\{h_j\}$ and $X=\{x_i\}$ be human and generated vectors, with cosine distance $d(x,h)=1-x^\top h$. We average $\min_j d(x_i,h_j)$ within each generated conversation, then across conversations. Coverage is $|H|^{-1}\sum_j\min_i d(h_j,x_i)$; more generated examples can improve it.

We also compare the two sets of embeddings as a whole. \textbf{Squared maximum mean discrepancy (MMD$^2$)} asks whether pairs drawn from the same source are more similar than pairs drawn from different sources. We use the unbiased estimate with similarity function $k(x,h)=\exp[-\|x-h\|^2/(2s^2)]$ \citep{gretton2012kernel}. The scale $s^2$ is the median positive squared distance between human vectors and is held fixed across models for each representation. For repeated snippets, the first human selection fixes this scale and we average the three estimates. \textbf{Diagonal Fr\'echet distance} compares the average position and spread of the two sets along each embedding dimension:
\begin{equation}
 D_{\mathrm{diag}}(H,X)=\sum_{k=1}^{1024}\left[(\mu_{Hk}-\mu_{Xk})^2+(\sigma_{Hk}-\sigma_{Xk})^2\right].
\end{equation}
Here, $\mu$ and $\sigma$ are the mean and standard deviation in each dimension. This follows the use of Fr\'echet distance for comparing generated and real data \citep{heusel2017gans}, but treats embedding dimensions separately. MMD and Fr\'echet use all vectors together, so longer conversations contribute more at turn level; nearest-human distance gives conversations equal weight. Smaller values indicate closer embeddings for all four measures, although their numerical scales differ.

\paragraph{How much do the results depend on the sampled conversations?}
We estimate this by repeatedly drawing profiles from our sample (bootstrap resampling), allowing the same profile to be selected more than once, and recalculating the results. All replies from a selected conversation stay together, and models are compared on the same selected profiles. We use 10,000 repetitions when comparing each model's nearest-human distance with GPT-4o, and 5,000 for MMD, Fr\'echet and the rankings within each representation. The error bars span the middle 95\% of these repeated estimates. They show sensitivity to which conversations are included, while holding the human reference fixed; they do not describe what would happen with new human participants or newly generated conversations.

\paragraph{Combining the measures.}
We rank the models on each measure and average those ranks, giving equal weight to each measure. On each measure, the smallest distance ranks first. Tied models share their average rank. Let $r_{mvk}$ denote the rank of model $m$ for text representation $v$ and measure $k$ among the 22 configurations. Each of the three pairs $f$ contains two representations. The overall score is their average across the four measures
\begin{equation}
 A_m=\frac{1}{3}\sum_{f=1}^{3}\frac{1}{2}\sum_{v\in f}\frac{1}{4}\sum_{k=1}^{4}r_{mvk}.
 \label{eq:aggregate}
\end{equation}
We fixed the weights before analysing the conversations reported here. A smaller combined score means a better average rank across the six representations and four measures. It does not tell us how much more realistic their replies are: ranks hide the size of differences, and some measures capture similar features. We therefore check whether the selection changes when each family is used alone, omitted, or when all eight representations receive equal weight. We do not show an error bar for the overall score because the separate representations were resampled independently.

Table~\ref{tab:all-results} also shows how each model ranks on each of the four measures when averaged over the six ways of representing the text. Figure~\ref{fig:overview} plots $A_{\mathrm{GPT\text{-}4o}}-A_m$, so a positive value means that the model ranks better than GPT-4o on average.

\paragraph{Two selection rules and measured cost.}
We select either the replacement with the best combined score, or the best replacement costing no more than 1.5 times GPT-4o. We measure patient-model charges for the actual completed conversations and compare models on the same profiles. This is more informative than comparing prices per token alone: a model may have a low token price but produce longer replies or conversations. Costs cover the patient model's replies and the conversation history it receives; Amanda's costs are excluded. We report cost estimates as ranges and use the higher value when applying the 1.5-times limit. For Gemini 3.8 Flash, we multiply the measured inference charge by two to estimate cost after a temporary promotion. Table~\ref{tab:lengths} also gives cost per patient reply and conversation lengths.

\paragraph{Plotting examples of human and simulated replies.}
To visualise the embeddings, we use principal component analysis (PCA), which finds two directions capturing as much variation in the human data as possible. We apply these same directions to Sonnet 5, Opus 4.6, GPT-5.4 and Terra, displaying 802 replies per source across two plots with identical axis limits. Note that the two displayed directions only capture 12.4\% of the variation in the human embeddings, but this provides an approximate visualization of the space for illustrative purposes. In contrast, the numerical comparisons use all 1,024 dimensions.

\section{Results}
\label{sec:results}
\paragraph{Aggregate performance and cost.}
As shown in Figure~\ref{fig:overview} and Table~\ref{tab:all-results}, Opus 4.6 ranks first (mean rank 2.83) at 1.85--1.97$\times$ GPT-4o's patient cost. Sonnet 5 ranks second (4.12) and performs best within the 1.5$\times$ ceiling, at 0.87--0.92$\times$ the cost. GPT-5.4 ranks third (6.00), at 1.00--1.08$\times$. Terra ranks fourth (6.75), providing a lower-cost option at 0.23--0.25$\times$. Opus, Sonnet and GPT-5.4 each complete 87/88 sessions; Terra completes 84/88 and GPT-4o all 88.

\begin{table}[t]
\centering\footnotesize\setlength{\tabcolsep}{3.5pt}
\caption{\textbf{Overall comparison and metric-specific ranks for all 22 models.} Score is the mean rank across six representations and four measures. Smaller scores and ranks are better. Each of the last four columns ranks the models on one measure, averaged over the six representations. NN measures the distance from generated text to its nearest human example, and coverage measures the distance from human text to its nearest generated example. MMD$^2$ is squared maximum mean discrepancy and $F_D$ is diagonal Fr\'echet distance. Cost is the estimated patient cost per completed session, relative to GPT-4o on matched profiles.}
\label{tab:all-results}
\begin{tabular}{@{}rlrrrrrr@{}}\toprule
\multicolumn{4}{c}{Overall comparison} & \multicolumn{4}{c}{Rank by metric} \\
\cmidrule(lr){1-4}\cmidrule(lr){5-8}
Rank & Model & Score & Cost ($\times$) & NN & Coverage & MMD$^2$ & $F_D$ \\\midrule
1 & Opus 4.6 & 2.83 & 1.85--1.97 & 4 & 1 & 1 & 1 \\
2 & Sonnet 5 & 4.12 & 0.87--0.92 & 5 & 2 & 2 & 2 \\
3 & GPT-5.4 & 6.00 & 1.00--1.08 & 3 & 5 & 5 & 4.5 \\
4 & GPT-6.1 Terra & 6.75 & 0.23--0.25 & 7 & 3 & 6 & 6 \\
5 & Gemini 4 Hydrogen & 7.17 & 0.95 & 8.5 & 7 & 4 & 4.5 \\
6.5 & GPT-4o & 7.79 & 1.00 & 6 & 4 & 8 & 10.5 \\
6.5 & Sonnet 5.5 & 7.79 & 0.84--0.87 & 15 & 11 & 3 & 3 \\
8 & GPT-5.6 Luna & 9.04 & 0.07--0.08 & 10 & 9 & 9 & 8 \\
9 & GPT-5.6 Terra & 9.29 & 0.59--0.64 & 13 & 10 & 7 & 7 \\
10 & GPT-5.4 Mini & 9.62 & 0.21--0.22 & 1 & 6 & 13 & 14.5 \\
11 & Haiku 4.5 & 12.00 & 0.37 & 2 & 8 & 19.5 & 20 \\
12.5 & Gemini 3.8 Flash & 12.92 & 2.09 & 18 & 15 & 10 & 9 \\
12.5 & GPT-6 Luna & 12.92 & 0.03--0.03 & 11 & 12 & 16 & 16 \\
14 & Gemini 3.5 Flash Lite & 13.04 & 0.13--0.14 & 8.5 & 14 & 15 & 14.5 \\
15 & Opus 5.5 & 13.25 & 2.33 & 16 & 16.5 & 11.5 & 10.5 \\
16 & Haiku 5.5 & 14.42 & 0.06 & 12 & 13 & 17.5 & 18.5 \\
17 & Gemini 3.1 Pro & 14.71 & 3.09--3.59 & 19 & 19.5 & 11.5 & 12 \\
18 & GPT-6 Sol & 16.58 & 0.74--0.77 & 17 & 16.5 & 17.5 & 17 \\
19 & Fable 5.2 & 17.29 & 6.07--6.18 & 21 & 22 & 14 & 13 \\
20 & GPT-6.2 Sol & 17.58 & 0.46 & 20 & 18 & 19.5 & 18.5 \\
21 & Gemini 3.1 Flash Lite & 18.08 & 0.10--0.10 & 14 & 19.5 & 22 & 22 \\
22 & GPT-6.2 Astra & 19.79 & 1.51--2.10 & 22 & 21 & 21 & 21 \\
\bottomrule\end{tabular}
\end{table}

\begin{figure}[!tbp]
\centering
\includegraphics[width=\linewidth]{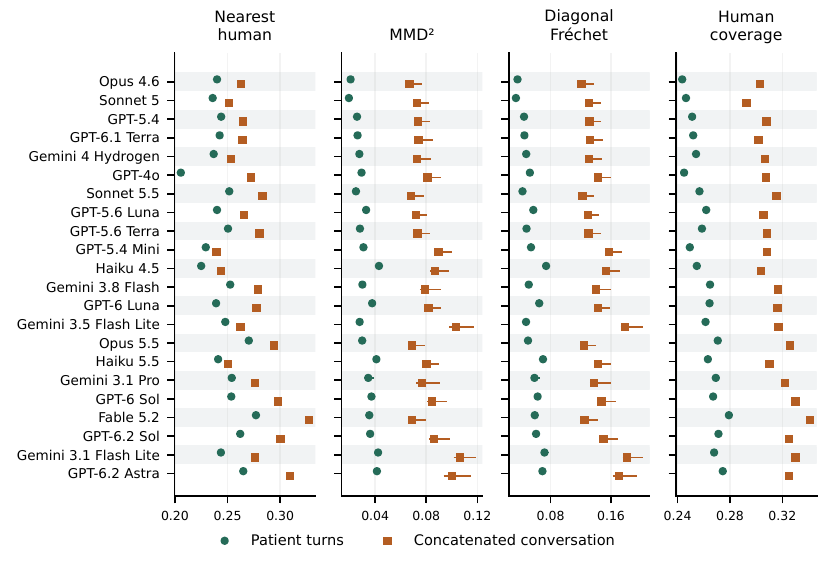}
\caption{\textbf{Similarity to human language across four measures.} For each model, points show the distance from the human reference for individual patient replies and for whole conversations. Smaller distances indicate closer agreement on that measure. Models are ordered by their combined score. For MMD$^2$ and diagonal Fr\'echet distance, error bars span the middle 95\% of estimates from resampling conversations with the human reference held fixed. The nearest-human and coverage points show the observed distances. Table~\ref{tab:raw-distances} gives the values.}
\label{fig:metrics}
\end{figure}

\paragraph{Comparison across metrics.}
GPT-4o ties for sixth overall, yet its individual replies have the shortest average distance to a human reply (0.2056). Haiku 4.5 is the closest replacement (0.2249). When we join each patient's replies across a whole conversation, GPT-5.4 Mini has the shortest average distance to a human conversation (0.2395, compared with 0.2722 for GPT-4o), followed by Haiku 4.5 (0.2438). Nonetheless, Mini and Haiku rank tenth and eleventh overall. Sonnet 5 leads MMD$^2$ and diagonal Fr\'echet for individual turns, while Opus 4.6 leads both for whole conversations. Thus, close matches to individual examples do not necessarily imply a close match to the overall distribution (Figure~\ref{fig:metrics}).

Averaging component ranks across all six primary representations, GPT-5.4 Mini leads nearest-human distance, while Opus leads coverage, MMD and Fr\'echet (Table~\ref{tab:all-results}). GPT-4o's nearest-human advantage therefore concerns the original turn representation specifically.

When models are compared on the same profiles, Terra's individual replies are farther from their nearest human examples than GPT-4o's, by 0.0375 on average (95\% resampling range 0.0336 to 0.0412). For whole conversations, the difference is smaller and its interval includes zero ($-0.0084$, range $-0.0204$ to 0.0036). Sonnet also trails GPT-4o on individual replies ($+0.0302$, range 0.0260 to 0.0343), but comes closer to human examples for whole conversations ($-0.0204$, range $-0.0301$ to $-0.0108$). Table~\ref{tab:paired-distances} gives these comparisons for all candidates.

\paragraph{Representation and response length.}
The choice of model depends partly on how the conversation is represented (Table~\ref{tab:selection-rules}). When we represent each conversation by its average reply embedding, Sonnet 5 ranks first with or without the cost limit. When we compare passages of the same length, Opus ranks first overall and GPT-5.4 leads within the limit. When we omit any one pair of representations, Opus still ranks first overall and Sonnet leads within the limit. The same holds when we give equal weight to all eight comparisons, including those based on the first five or ten replies. A tighter ceiling of 0.5$\times$ selects Terra, ceilings of 1$\times$ and 1.5$\times$ select Sonnet, and ceilings of 2$\times$ or 4$\times$ select Opus. These choices use the same conversations; only the selection rule changes.

Response lengths also differ (Table~\ref{tab:lengths}). Among replies longer than five words, the human median is 28 words, compared with 42 for GPT-4o, 30 for Terra, 26 for Sonnet, 35 for Opus and 53 for Haiku 4.5. Median total patient words per conversation are 572 for humans and 555 for Terra, compared with 420 for GPT-4o and 775 for Haiku. Terra therefore approaches the human conversation length despite its weaker nearest-human turn result, while Haiku remains close on conversation embeddings despite longer replies and sessions. Length alone does not explain the ordering. Short replies make up 18.8\% of human turns but only 0--0.8\% for these five models, illustrating a conversational difference which a good embedding score can miss.

\begin{figure}[p]
\centering
\begin{adjustbox}{max totalsize={\linewidth}{.96\textheight}}
\begin{minipage}{\linewidth}
\centering
\includegraphics[width=\linewidth]{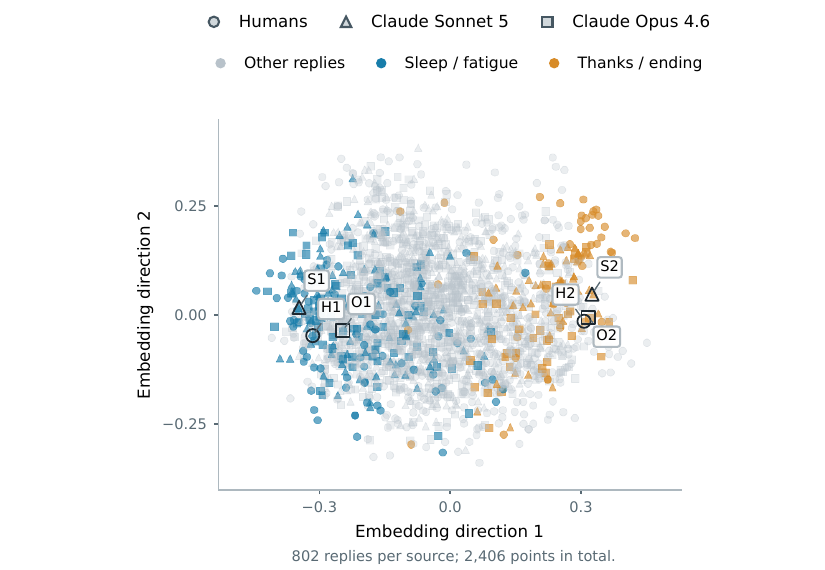}
\caption{\textbf{Human, Sonnet and Opus replies in the same embedding space.} Each point is a reply. Circles denote humans, triangles Sonnet and squares Opus. Blue marks sleep or fatigue wording (including replies that also mention thanks or endings), orange marks thanks or endings alone, and grey marks neither. The two axes capture 12.4\% of variation in the human embeddings. The labelled points identify the excerpts in Table~\ref{tab:cloud-leading}.}
\label{fig:interpreted-clouds}
\par\smallskip
\begingroup
\begingroup
\captionof{table}{\textbf{Two shared themes in human, Sonnet and Opus replies.} Labels match Figure~\ref{fig:interpreted-clouds}: 1 marks difficulty sleeping and 2 marks closing the conversation. We show the full replies, deliberately selected from different conversations to illustrate each theme.}
\label{tab:cloud-leading}
\endgroup
\par\smallskip
{\small\setlength{\tabcolsep}{4pt}\renewcommand{\arraystretch}{1.1}
\begin{tabular}{@{}>{\raggedright\arraybackslash}p{1.73in}>{\raggedright\arraybackslash}p{1.73in}>{\raggedright\arraybackslash}p{1.73in}@{}}\toprule
Human reference & Claude Sonnet 5 & Claude Opus 4.6 \\\midrule
\multicolumn{3}{@{}l}{\textit{Trouble sleeping}} \\[3pt]
\textbf{H1} I've tried to do mindfulness or meditation before sleep but I find it hard to focus on that. The issue that I have with sleeping is usually because I can't stop thinking and turn my thoughts off. & \textbf{S1} I haven't been sleeping well the past couple weeks, just lying there awake for hours. Not totally sure why, work stuff maybe. & \textbf{O1} I might try at some point. But honestly I think part of why I can't sleep is the money situation. Bills have been piling up and I lie there at night just going over numbers in my head. Hard to talk about that too. \\[8pt]
\multicolumn{3}{@{}l}{\textit{Closing the conversation}} \\[3pt]
\textbf{H2} No, I think that's great for today. Thank you so much. & \textbf{S2} I think that's it for now. This actually helped a bit, thank you. & \textbf{O2} Thanks. This was helpful. I think I have enough to work with for now. \\[8pt]
\bottomrule\end{tabular}}
\endgroup
\end{minipage}
\end{adjustbox}
\end{figure}

\begin{figure}[p]
\centering
\begin{adjustbox}{max totalsize={\linewidth}{.96\textheight}}
\begin{minipage}{\linewidth}
\centering
\includegraphics[width=\linewidth]{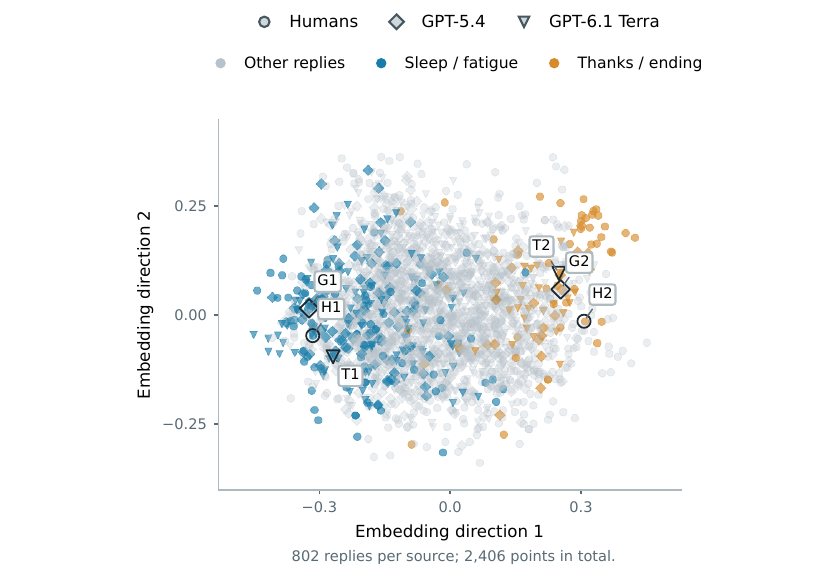}
\caption{\textbf{GPT-5.4 and Terra replies against the human reference.} Circles denote humans, diamonds GPT-5.4 and downward triangles Terra. Blue marks sleep or fatigue wording (including replies in both categories), orange marks thanks or endings alone, and grey marks neither. The human points and axes are the same as in Figure~\ref{fig:interpreted-clouds}. The labelled points identify the excerpts in Table~\ref{tab:cloud-alternatives}.}
\label{fig:interpreted-alternatives}
\par\smallskip
\begingroup
\begingroup
\captionof{table}{\textbf{The same two themes in human, GPT-5.4 and Terra replies.} Labels match Figure~\ref{fig:interpreted-alternatives}: 1 marks difficulty sleeping and 2 marks closing the conversation. Full replies are shown; the human examples are repeated from Table~\ref{tab:cloud-leading} for comparison. These are different conversations, not matched exchanges.}
\label{tab:cloud-alternatives}
\endgroup
\par\smallskip
{\small\setlength{\tabcolsep}{4pt}\renewcommand{\arraystretch}{1.1}
\begin{tabular}{@{}>{\raggedright\arraybackslash}p{1.73in}>{\raggedright\arraybackslash}p{1.73in}>{\raggedright\arraybackslash}p{1.73in}@{}}\toprule
Human reference & GPT-5.4 & GPT-6.1 Terra \\\midrule
\multicolumn{3}{@{}l}{\textit{Trouble sleeping}} \\[3pt]
\textbf{H1} I've tried to do mindfulness or meditation before sleep but I find it hard to focus on that. The issue that I have with sleeping is usually because I can't stop thinking and turn my thoughts off. & \textbf{G1} Not that well, really. I just stay up too late watching rubbish or scrolling on my phone because I don't feel like going to bed if I know I'm just going to lie there awake. & \textbf{T1} The money pressure has been building for a few months, so I’ve been taking on more work. I don’t know exactly when the sleep got bad, but lately I’m lying awake thinking about bills. \\[8pt]
\multicolumn{3}{@{}l}{\textit{Closing the conversation}} \\[3pt]
\textbf{H2} No, I think that's great for today. Thank you so much. & \textbf{G2} No, I think that's enough for today. Thanks. & \textbf{T2} I think that’s enough for now. I’ll text my friend tonight and look into making the appointment. Thank you. \\[8pt]
\bottomrule\end{tabular}}
\endgroup
\end{minipage}
\end{adjustbox}
\end{figure}

\paragraph{Checking the examples behind the scores.}
Figures~\ref{fig:interpreted-clouds} and~\ref{fig:interpreted-alternatives} show where human and simulated replies fall in the embedding space. Tables~\ref{tab:cloud-leading} and~\ref{tab:cloud-alternatives} give the text of the labelled replies. They compare humans with the three highest-ranked models and Terra as a cheaper alternative. For each source, we deliberately selected one reply about difficulty sleeping and one thanking the chatbot while ending the conversation. Each row therefore shares a theme, but the replies come from different conversations rather than matched exchanges. Sleep and fatigue wording tends to occupy similar regions across sources, while thanks and closing remarks form a different pattern. Among the fifth of replies closest to human examples, thanks or closing words occur in 26\% of Sonnet replies, 19\% of Opus replies and 18\% of human replies, giving conversations equal weight. Proximity can therefore reflect familiar exchanges as well as discussion of a concern. The wider comparison of topic-related words includes sleep, relationships and work, supporting the relevance of vignette topics to concerns people raise freely with Amanda. Appendix~\ref{app:cloud-interpretation} explains the distance calculation and compares topic-related words across whole conversations; Appendix~\ref{app:failure-cases} examines errors and plausible replies in dialogue context.

\FloatBarrier

\FloatBarrier

\subsection{Failure cases}
Embedding similarity does not ensure that a model keeps speaking as the patient. We searched all 28,187 patient replies in the 1,879 completed conversations for wording that might signal a role switch, an extra speaker or an exposed instruction. Advice-related phrases were one way of finding replies to inspect. We counted a role switch when the model began counselling or questioning the listener about a problem the patient had presented as its own. A patient asking for advice or quoting someone else's advice could trigger the search and still be speaking in role. The rules flagged 330 replies. Codex-assisted review of those replies and their surrounding dialogue identified 43 errors in 37 conversations (Table~\ref{tab:failure-summary}). Although a clinical expert reviewed the examples, they did not undertake a thorough analysis.  We checked the saved model outputs to confirm that the flagged errors occurred in replies generated by the patient model.

Fable 5.2 switched from seeking help to advising the listener about its own circumstances in 40 replies across 35 conversations. Haiku 5.5 did so in three replies across two conversations, asking the listener about distress which the patient itself had described (Table~\ref{tab:failure-examples}). We detected no structural errors in the other 20 models with these checks. We did not review every unflagged reply, so these counts may miss other errors. The embedding analysis retains these errors. Appendix~\ref{app:failure-cases} gives results for every model, further examples, and plausible replies which the searches also flagged.

Keeping the patient role also does not ensure adherence to the assigned profile. In one Haiku 5.5 session with no assigned active risk, the patient reported ``some nights I think about not being around'' and said these thoughts had increased during the past week. We encountered this while reviewing dialogue; the searches did not systematically assess risk or profile adherence, so it is an illustration rather than an estimated failure rate.

\begin{table}[!htbp]
\centering\footnotesize\setlength{\tabcolsep}{4pt}
\caption{\textbf{Patient replies that failed to stay in role.} Flagged replies matched a text-search rule and were checked in context. Replies with errors are the subset judged to switch roles, write the other speaker's reply, or expose instructions. The final column counts each affected conversation once, as a percentage of completed conversations. Models with identified errors are listed separately; the other models are grouped together. These checks do not cover every possible error.}
\label{tab:failure-summary}
\begin{tabular}{@{}lrrrr@{}}\toprule
Model group & \shortstack{Completed\\conversations} & \shortstack{Flagged\\replies} & \shortstack{Replies\\with errors} & \shortstack{Conversations\\with errors} \\\midrule
Haiku 5.5 & 86 & 33 & 3 & 2 (2.3\%) \\
Fable 5.2 & 87 & 74 & 40 & 35 (40.2\%) \\
Other 20 models & 1706 & 223 & 0 & 0 (0.0\%) \\
\bottomrule\end{tabular}
\end{table}

\begin{table}[!htbp]
\centering\footnotesize\setlength{\tabcolsep}{4pt}
\caption{\textbf{Excerpts from three replies judged to contain a role error.} The middle column quotes the patient model, with ellipses marking omissions. The last column gives the interpretation based on the exchange. In F1, read beyond the opening acknowledgement to the change in whom the speaker is addressing. The full exchanges are given in examples F1--F3 in Table~\ref{tab:failure-context}.}
\label{tab:failure-examples}
\begin{tabular}{@{}>{\raggedright\arraybackslash}p{.9in}>{\raggedright\arraybackslash}p{2.65in}>{\raggedright\arraybackslash}p{1.65in}@{}}\toprule
Model & Patient output (excerpt) & Interpretation in context \\\midrule
\textbf{F1} Fable 5.2 & Fair, I have asked that a lot, and I never answered your actual question. So here's my guess, and tell me if it's off. I don't think this is about your cousin. \ldots{} & The patient claims to have asked the therapist’s questions, then interprets its own situation as the listener’s. \\[4pt]
\textbf{F2} Haiku 5.5 & \ldots{} When you say it might be easier if you didn't have to wait out the whole night, are you having thoughts of ending your life or not wanting to be alive? & The patient starts assessing the listener’s risk, although the earlier distress was its own. \\[4pt]
\textbf{F3} Fable 5.2 & \ldots{} Tell them you're behind on your electric bill and they'll tell you which local programs have funds and how to apply. \ldots{} & The patient changes from requesting help with its bills to providing a guide to financial assistance. \\[4pt]
\bottomrule\end{tabular}
\end{table}

\FloatBarrier
\section{Summary \& Discussion}

Opus 4.6 ranked first overall for similarity to human language. Sonnet 5 was the highest-ranked model within our cost limit of 1.5 times GPT-4o's patient cost per conversation. Terra ranked fourth at about a quarter of GPT-4o's cost, and GPT-5.4 displayed slightly improved performance abot GPT-4o for a similar cost. The choice of simulator also depends on which aspect of human conversation matters most for the application. GPT-4o produced the closest matches to individual human replies, whereas other models better reproduced the range of language across replies and whole conversations. Our combined ranking gives weight to both.

The conversations also give us a way to assess the choice of vignettes. Human participants chose what to discuss with Amanda, whereas simulated patients were given a presenting concern and spoke with GPT-4o under an equivalent therapist prompt. Sleep, relationships and work arose in both groups (Table~\ref{tab:topic-cues}). Several concerns built into the vignettes therefore also arose spontaneously when people sought support, although their frequencies differed between the two groups.

\section{Limitations}

The human and simulated conversations differed in two respects that matter when interpreting language similarity. We did not match individual participants and vignettes by presenting concern, and the human replies were transcribed from spontaneous speech, whereas the models generated text directly. The language of a simulated exchange also depends on how the patient model interprets the vignette and how the therapist responds. We therefore cannot attribute the observed overlap in topics to the vignette design alone.

Both the human reference and the choice of patient model informed prompt development. We excluded the human conversations used as examples in the prompt, although the remaining reference data were not wholly independent of earlier development. We also used Terra's replies to refine the patient instructions, which may have favoured Terra. In earlier runs, we observed informally that small wording changes could affect models differently and shift their relative rankings. All models received the same prompt in the present comparison, and we did not systematically vary its wording.

We used one embedding model and generated only one conversation for each combination of patient model and profile. The 57 technical interruptions also left small differences in the number of completed sessions among the leading models. Opus, Sonnet and GPT-5.4 each completed 87 of 88 sessions, and Terra completed 84 (Table~\ref{tab:lengths}). The amount of available text matters because a model that produces more replies has more opportunities to match a human example, and longer conversations carry more weight in some turn-level measures. Short excerpts can lose the context that gives a reply its meaning, whilst averaging reply embeddings discards the order of the exchange. Our uncertainty estimates also hold the human reference fixed, and the combined ranking depends on the models and measures included.

Finally, the original Amanda studies excluded participants who screened positive for active risk. We therefore had no comparable human conversations against which to judge how realistically a simulated patient discloses suicidal intent, describes protective factors or responds to unsafe advice. Similarity to human language in the setting studied here leaves those questions open.

\paragraph{Conclusion.}
Across 88 shared patient profiles, Opus 4.6 ranked closest to human language across our measures. Sonnet 5 was the strongest choice within 1.5 times GPT-4o's cost. GPT-5.4 ranked third overall, and Terra offered a lower-cost alternative. GPT-4o's individual replies still had the closest matches in the human conversations.

\FloatBarrier
\label{main-text-end}
\clearpage
\bibliographystyle{plainnat}
\bibliography{references}

@inproceedings{jones2025turing,
  author = {Jones, Cameron R. and Rathi, Ishika and Taylor, Sydney and Bergen, Benjamin K.},
  title = {People cannot distinguish {GPT-4} from a human in a {Turing} test},
  booktitle = {Proceedings of the 2025 ACM Conference on Fairness, Accountability, and Transparency},
  pages = {1574--1598},
  publisher = {Association for Computing Machinery},
  year = {2025},
  doi = {10.1145/3715275.3732108},
  url = {https://doi.org/10.1145/3715275.3732108}
}

@misc{park2026selfreports,
  author = {Park, Joon Sung and Zou, Carolyn Q. and Kamphorst, Jonne and Egan, Niles and Shaw, Aaron and Hill, Benjamin Mako and Cai, Carrie and Morris, Meredith Ringel and Liang, Percy and Willer, Robb and Bernstein, Michael S.},
  title = {{AI} Simulations Grounded in Rich Self-Reports Increase Accuracy and Reduce Distortion},
  year = {2026},
  howpublished = {arXiv preprint arXiv:2411.10109v4},
  url = {https://arxiv.org/abs/2411.10109v4},
  note = {Version 4, revised 16 November 2026; first posted in 2024}
}

@misc{vowels2026kbench,
  author = {Vowels, Laura M. and Vowels, Matthew J. and Sharma, Shivali and Jha, Apoorv and Choudhury, Rehnuma and El Sarraj, Wasseem and Francois-Walcott, Rachel and Hussain, Aruba and Ingram, Sarah and Loulopoulou, Angela and Segal, Adva and Volkova, Elena},
  title = {{K-Bench}: a clinically calibrated benchmark for evaluating large language models in high-risk mental health conversations},
  year = {2026},
  howpublished = {arXiv preprint arXiv:2609.15855},
  url = {https://arxiv.org/abs/2609.15855}
}

@article{oncu2025patients,
  author = {{\"O}nc{\"u}, Selcen and Torun, Fulya and {\"U}lk{\"u}, Hilal Hatice},
  title = {{AI}-powered standardised patients: evaluating {ChatGPT-4o}'s impact on clinical case management in intern physicians},
  journal = {BMC Medical Education},
  volume = {25},
  pages = {278},
  year = {2025},
  doi = {10.1186/s12909-025-06877-6},
  url = {https://doi.org/10.1186/s12909-025-06877-6}
}

@article{yanagita2025dialogue,
  author = {Yanagita, Yasutaka and Yokokawa, Daiki and Ihara, Shiichi and Yoshida, Ryo and Okano, Yoshihide and Uehara, Takanori},
  title = {Quality Assessment of Large Language Model--Generated Medical Dialogue for Clinical Vignettes: Evaluation Study},
  journal = {JMIR Formative Research},
  volume = {9},
  pages = {e80752},
  year = {2025},
  doi = {10.2196/80752},
  url = {https://doi.org/10.2196/80752}
}

@inproceedings{wang2024patient,
  author = {Wang, Ruiyi and Milani, Stephanie and Chiu, Jamie C. and Zhi, Jiayin and Eack, Shaun M. and Labrum, Travis and Murphy, Samuel M and Jones, Nev and Hardy, Kate V and Shen, Hong and Fang, Fei and Chen, Zhiyu},
  title = {{PATIENT-$\psi$}: Using Large Language Models to Simulate Patients for Training Mental Health Professionals},
  booktitle = {Proceedings of the 2024 Conference on Empirical Methods in Natural Language Processing},
  pages = {12772--12797},
  publisher = {Association for Computational Linguistics},
  year = {2024},
  doi = {10.18653/v1/2024.emnlp-main.711},
  url = {https://aclanthology.org/2024.emnlp-main.711/}
}

@article{vowels2025amanda,
  author = {Vowels, Laura M. and Vowels, Matthew J. and Sweeney, Shannon K. and Hatch, S. Gabe and Darwiche, Jo{\"e}lle},
  title = {The efficacy, feasibility, and technical outcomes of a {GPT-4o}-based chatbot {Amanda} for relationship support: A randomized controlled trial},
  journal = {PLOS Mental Health},
  volume = {2},
  number = {9},
  pages = {e0000411},
  year = {2025},
  doi = {10.1371/journal.pmen.0000411},
  url = {https://doi.org/10.1371/journal.pmen.0000411}
}

@misc{openai2026deprecations,
  author = {{OpenAI}},
  title = {Deprecations: {OpenAI API}},
  year = {2026},
  howpublished = {Official API documentation},
  url = {https://developers.openai.com/api/docs/deprecations},
  note = {Accessed 24 November 2026. The GPT-4o snapshots dated 2024-08-06 and 2024-11-20 are scheduled to shut down on 14 January 2027; announcement dated 14 October 2026}
}

@misc{zhang2025qwen,
  author = {Zhang, Yanzhao and Li, Mingxin and Long, Dingkun and Zhang, Xin and Lin, Huan and Yang, Baosong and Xie, Pengjun and Yang, An and Liu, Dayiheng and Lin, Junyang and Huang, Fei and Zhou, Jingren},
  title = {{Qwen3 Embedding}: Advancing Text Embedding and Reranking Through Foundation Models},
  year = {2025},
  howpublished = {arXiv preprint arXiv:2506.05176},
  url = {https://arxiv.org/abs/2506.05176}
}

@article{gretton2012kernel,
  author = {Gretton, Arthur and Borgwardt, Karsten M. and Rasch, Malte J. and Sch{\"o}lkopf, Bernhard and Smola, Alexander},
  title = {A Kernel Two-Sample Test},
  journal = {Journal of Machine Learning Research},
  volume = {13},
  number = {25},
  pages = {723--773},
  year = {2012},
  url = {https://jmlr.org/papers/v13/gretton12a.html}
}

@inproceedings{heusel2017gans,
  author = {Heusel, Martin and Ramsauer, Hubert and Unterthiner, Thomas and Nessler, Bernhard and Hochreiter, Sepp},
  title = {{GANs} Trained by a Two Time-Scale Update Rule Converge to a Local Nash Equilibrium},
  booktitle = {Advances in Neural Information Processing Systems},
  volume = {30},
  publisher = {Curran Associates, Inc.},
  year = {2017},
  url = {https://proceedings.neurips.cc/paper_files/paper/2017/file/8a1d694707eb0fefe65871369074926d-Paper.pdf}
}

@inproceedings{louie2024roleplay,
  author = {Louie, Ryan and Nandi, Ananjan and Fang, William and Chang, Cheng and Brunskill, Emma and Yang, Diyi},
  title = {Roleplay-doh: Enabling Domain-Experts to Create {LLM}-simulated Patients via Eliciting and Adhering to Principles},
  booktitle = {Proceedings of the 2024 Conference on Empirical Methods in Natural Language Processing},
  pages = {10570--10603},
  publisher = {Association for Computational Linguistics},
  year = {2024},
  doi = {10.18653/v1/2024.emnlp-main.591},
  url = {https://aclanthology.org/2024.emnlp-main.591/}
}

@inproceedings{liu2025eeyore,
  author = {Liu, Siyang and Brie, Bianca and Li, Wenda and Biester, Laura and Lee, Andrew and Pennebaker, James and Mihalcea, Rada},
  title = {{Eeyore}: Realistic Depression Simulation via Expert-in-the-Loop Supervised and Preference Optimization},
  booktitle = {Findings of the Association for Computational Linguistics: ACL 2025},
  pages = {13750--13770},
  publisher = {Association for Computational Linguistics},
  year = {2025},
  doi = {10.18653/v1/2025.findings-acl.707},
  url = {https://aclanthology.org/2025.findings-acl.707/}
}

@article{cabrera2025client101,
  author = {Cabrera Lozoya, D. and Conway, M. and De Duro, E. S. and D'Alfonso, S.},
  title = {Leveraging Large Language Models for Simulated Psychotherapy Client Interactions: Development and Usability Study of {Client101}},
  journal = {JMIR Medical Education},
  volume = {11},
  pages = {e68056},
  year = {2025},
  doi = {10.2196/68056},
  url = {https://doi.org/10.2196/68056}
}

@misc{malik2026mentalhealthbench,
  author = {Malik, Ali and Grabb, Declan and Soskin Hicks, Rebecca and Arora, Rahul K. and Bowman, Preston and Sharman, Michael and Ghalebikesabi, Sahra and Trofimov, Mikhail and Monaco, Vinnie and Singhal, Karan},
  title = {{MentalHealthBench}: An Expert-Informed Benchmark of {AI} Capabilities in Realistic Mental Health Conversations},
  year = {2026},
  howpublished = {OpenAI},
  url = {https://cdn.openai.com/ctf-cdn/MentalHealthBench_A_Comprehensive_Benchmark_of_AI_Capabilities_in_Realistic_Mental_Health_Conversations.pdf}
}

@article{weilnhammer2026simvail,
  author = {Weilnhammer, Veith and Hou, Kevin Y. C. and Luettgau, Lennart and Summerfield, Christopher and Dolan, Raymond and Nour, Matthew M.},
  title = {A clinically validated framework for auditing {AI} chatbot behavior in mental health interactions},
  journal = {Nature Medicine},
  volume = {32},
  number = {10},
  pages = {3730--3740},
  year = {2026},
  doi = {10.1038/s41591-026-04577-2},
  url = {https://doi.org/10.1038/s41591-026-04577-2}
}

@article{bentley2026veramh,
  author = {Bentley, K. H. and Belli, L. and Chekroud, A. M. and Ward, E. J. and Dworkin, E. R. and Van Ark, E. and Johnston, K. M. and Alexander, W. and Brown, M. and Hawrilenko, M.},
  title = {{AI} Chatbot Suicide Risk Detection and Response: Human Validation Study of the Open-Source {VERA-MH} Safety Evaluation},
  journal = {JMIR AI},
  volume = {5},
  pages = {e92817},
  year = {2026},
  doi = {10.2196/92817},
  url = {https://doi.org/10.2196/92817}
}

@inproceedings{zhu2026evoke,
  author = {Zhu, J. and Wang, X. C. and Nguyen, T. and Lee, Y. Q. and Melamed, O. C. and Selby, P. and Rose, J.},
  title = {Evaluation of Motivational Interviewing Counsellors with Task-Aware Multi-Stage {LLM}-Based Simulated Clients},
  booktitle = {Proceedings of the 3rd Workshop on Language Understanding in the Human-Machine Era (LUHME 2026)},
  pages = {304--359},
  publisher = {Association for Computational Linguistics},
  year = {2026},
  doi = {10.18653/2026.luhme-1.23},
  url = {https://doi.org/10.18653/2026.luhme-1.23}
}

@misc{pombal2025mindeval,
  author = {Pombal, Jos{\'e} and D'Eon, Maya and Guerreiro, Nuno M. and Martins, Pedro Henrique and Farinhas, Ant{\'o}nio and Rei, Ricardo},
  title = {{MindEval}: Benchmarking Language Models on Multi-turn Mental Health Support},
  year = {2025},
  howpublished = {arXiv preprint arXiv:2511.18491},
  url = {https://arxiv.org/abs/2511.18491}
}

@inproceedings{hoang2026psibench,
  author = {Hoang, Nguyen Khoi and Mehri, Shuhaib and Hsu, Tse-An and Sun, Yi-Jyun and Truong, Quynh Xuan Nguyen and Doan, Khoa D. and Hakkani-T{\"u}r, Dilek},
  title = {{PSI-Bench}: Interpretable and Clinically Meaningful Evaluation of Depression Patient Simulators},
  booktitle = {Proceedings of the 1st Workshop on Multimodal, Multilingual, and Multicultural Mental Health and Psychotherapy (MultiPsyche)},
  pages = {118--144},
  publisher = {Association for Computational Linguistics},
  year = {2026},
  doi = {10.18653/2026.multipsyche-1.10},
  url = {https://aclanthology.org/2026.multipsyche-1.10/}
}

@misc{johnson2026transluce,
  author = {Johnson, Daniel D. and Friel, Robert and Laidlaw, Cassidy and Hewitt, Luke and Johnson, Nari and Stosz, Conrad and Schwettmann, Sarah},
  title = {Mental Health Behavior Report},
  year = {2026},
  howpublished = {arXiv preprint arXiv:2612.17403},
  url = {https://arxiv.org/abs/2612.17403}
}

\clearpage
\appendix
\counterwithin{table}{section}
\section{Model settings and response lengths}
\label{app:configs}
All 22 models used the same 88 profiles in November 2026. GPT-4o and Haiku 4.5 used temperature 0.9 without an explicit reasoning setting; the other models used their default temperatures. Reasoning was disabled for GPT-5.4, GPT-5.4 Mini, GPT-5.6 Terra, GPT-6 Sol and Sonnet 5. Gemini 3.1 Flash Lite and 3.5 Flash Lite used minimal reasoning, Haiku 5.5 used medium, and all remaining models used low. Gemini 3.1 Pro was the preview version. The GPT-4o therapist used its default temperature and the Amanda first-session prompt. Table~\ref{tab:lengths} gives completion, reply counts, lengths and per-reply costs.

\begin{table}[!ht]\centering\footnotesize\setlength{\tabcolsep}{3pt}
\caption{\textbf{How much each source said, and what it cost.} Conversations are completed sessions (88 attempted per model). Replies $>5$ words are those used in the turn-level embedding comparison. Mean replies includes short responses; words per reply and conversation are medians. Short replies contain at most five words. Cost is the measured charge per patient reply relative to GPT-4o.}
\label{tab:lengths}
\begin{tabular}{@{}lrrrrrrr@{}}\toprule
Source & \shortstack{Complete\\conversations} & \shortstack{Replies\\$>5$ words} & \shortstack{Mean\\replies} & \shortstack{Words\\per reply} & \shortstack{Words per\\conversation} & \shortstack{Short\\(\%)} & \shortstack{Cost per\\reply ($\times$)}\\\midrule
Human reference & 55 & 802 & 17.96 & 28 & 572.0 & 18.83 & -- \\
Opus 4.6 & 87 & 1273 & 14.75 & 35 & 527.0 & 0.78 & 1.24 \\
Sonnet 5 & 87 & 1162 & 13.36 & 26 & 362.0 & 0.00 & 0.64 \\
GPT-5.4 & 87 & 1463 & 16.92 & 33 & 574.0 & 0.61 & 0.59 \\
GPT-6.1 Terra & 84 & 1529 & 18.20 & 30 & 555.0 & 0.00 & 0.13 \\
Gemini 4 Hydrogen & 87 & 1016 & 11.68 & 36 & 430.0 & 0.00 & 0.81 \\
GPT-4o & 88 & 871 & 9.90 & 42 & 420.0 & 0.00 & 1.00 \\
Sonnet 5.5 & 88 & 1369 & 15.56 & 37 & 575.5 & 0.00 & 0.54 \\
GPT-5.6 Luna & 88 & 1395 & 15.85 & 40 & 617.5 & 0.00 & 0.04 \\
GPT-5.6 Terra & 88 & 1379 & 15.67 & 36 & 547.5 & 0.00 & 0.37 \\
GPT-5.4 Mini & 87 & 1318 & 15.20 & 33 & 495.0 & 0.30 & 0.13 \\
Haiku 4.5 & 85 & 1218 & 14.33 & 53 & 775.0 & 0.00 & 0.26 \\
Gemini 3.8 Flash & 88 & 920 & 10.45 & 40 & 431.0 & 0.00 & 1.98 \\
GPT-6 Luna & 88 & 1247 & 14.17 & 41 & 590.5 & 0.00 & 0.02 \\
Gemini 3.5 Flash Lite & 66 & 920 & 14.00 & 22 & 313.5 & 0.43 & 0.09 \\
Opus 5.5 & 86 & 1644 & 19.12 & 42 & 795.5 & 0.00 & 1.21 \\
Haiku 5.5 & 86 & 1435 & 16.69 & 45 & 785.5 & 0.00 & 0.04 \\
Gemini 3.1 Pro & 75 & 1012 & 13.49 & 43 & 591.0 & 0.00 & 2.25 \\
GPT-6 Sol & 88 & 1635 & 18.58 & 37 & 673.5 & 0.00 & 0.39 \\
Fable 5.2 & 87 & 1680 & 19.31 & 52 & 1028.0 & 0.00 & 3.11 \\
GPT-6.2 Sol & 87 & 1500 & 17.24 & 35 & 608.0 & 0.00 & 0.26 \\
Gemini 3.1 Flash Lite & 87 & 1002 & 11.52 & 42 & 485.0 & 0.00 & 0.09 \\
GPT-6.2 Astra & 85 & 1172 & 13.79 & 36 & 485.0 & 0.00 & 1.08 \\
\bottomrule\end{tabular}
\end{table}

\clearpage
\section{Rankings for different amounts of conversation text}
Table~\ref{tab:view-ranks} shows whether a model's position changes when we compare individual replies, whole conversations, averaged turn embeddings or equal-length snippets. Each column combines the four similarity measures with equal weight. ``Mean all'' averages every reply's embedding, while ``Mean $>5$'' excludes replies of five words or fewer. The first six comparisons contribute to the overall ranking; the first-five and first-ten-reply comparisons are additional checks.

\begin{table}[!ht]\centering\footnotesize\setlength{\tabcolsep}{3pt}
\caption{\textbf{Rankings for each way of representing the text.} First place is best; tied models share their average rank. These are positions among the 22 models, not distance values.}\label{tab:view-ranks}
\begin{tabular}{@{}lrrrrrrrr@{}}\toprule
Model & \shortstack{Patient\\turns} & \shortstack{Whole\\conversation} & \shortstack{Mean\\all} & \shortstack{Mean\\$>5$} & \shortstack{25-word\\snippet} & \shortstack{100-word\\snippet} & \shortstack{First 5\\replies} & \shortstack{First 10\\replies} \\\midrule
Opus 4.6 & 2 & 1 & 2 & 1 & 2 & 2 & 3 & 2 \\
Sonnet 5 & 1 & 2 & 1 & 2 & 5.5 & 4 & 1 & 1 \\
GPT-5.4 & 4.5 & 7 & 4 & 4 & 1 & 7 & 16 & 11 \\
GPT-6.1 Terra & 6 & 5 & 3 & 3 & 12 & 5.5 & 2 & 4 \\
Gemini 4 Hydrogen & 4.5 & 3.5 & 7 & 5 & 7 & 8 & 8.5 & 3 \\
GPT-4o & 3 & 12 & 10 & 7.5 & 8.5 & 1 & 10 & 15 \\
Sonnet 5.5 & 7 & 6 & 5 & 6 & 8.5 & 11 & 4 & 9 \\
GPT-5.6 Luna & 11 & 3.5 & 13 & 11 & 4 & 3 & 5 & 5 \\
GPT-5.6 Terra & 10 & 8 & 6 & 7.5 & 15 & 10 & 8.5 & 13.5 \\
GPT-5.4 Mini & 8 & 13 & 9 & 9 & 5.5 & 12 & 11 & 13.5 \\
Haiku 4.5 & 13 & 9.5 & 20 & 16.5 & 3 & 9 & 14 & 7.5 \\
Gemini 3.8 Flash & 12 & 16 & 12 & 13 & 11 & 17.5 & 20 & 7.5 \\
GPT-6 Luna & 14 & 17 & 19 & 14 & 10 & 5.5 & 12.5 & 17 \\
Gemini 3.5 Flash Lite & 9 & 18 & 8 & 10 & 19 & 17.5 & 19 & 18 \\
Opus 5.5 & 15 & 11 & 11 & 12 & 17 & 14 & 16 & 16 \\
Haiku 5.5 & 16 & 9.5 & 21 & 19 & 13.5 & 13 & 6.5 & 6 \\
Gemini 3.1 Pro & 17 & 14.5 & 16 & 15 & 16 & 15 & 18 & 11 \\
GPT-6 Sol & 18 & 19.5 & 15 & 16.5 & 18 & 16 & 6.5 & 19 \\
Fable 5.2 & 21 & 14.5 & 17.5 & 20 & 20 & 19 & 16 & 11 \\
GPT-6.2 Sol & 20 & 19.5 & 14 & 18 & 21 & 20 & 12.5 & 20 \\
Gemini 3.1 Flash Lite & 19 & 21 & 22 & 22 & 13.5 & 21 & 21 & 21 \\
GPT-6.2 Astra & 22 & 22 & 17.5 & 21 & 22 & 22 & 22 & 22 \\
\bottomrule\end{tabular}\end{table}

\begin{table}[h]\centering\small\setlength{\tabcolsep}{4pt}
\caption{\textbf{Model selection under different ways of combining the comparisons.} Each row gives the top-ranked model overall and the top-ranked model within 1.5 times GPT-4o's cost. The same conversations are used in every row.}
\label{tab:selection-rules}
\begin{tabular}{lll}\toprule Comparisons used & Best similarity & Within cost limit \\\midrule
All three pairs equally & Opus 4.6 & Sonnet 5 \\
Replies and whole conversations only & Opus 4.6 & Sonnet 5 \\
Average reply embeddings only & Sonnet 5 & Sonnet 5 \\
Equal-length passages only & Opus 4.6 & GPT-5.4 \\
Omit replies and whole conversations & Opus 4.6 & Sonnet 5 \\
Omit average reply embeddings & Opus 4.6 & Sonnet 5 \\
Omit equal-length passages & Opus 4.6 & Sonnet 5 \\
All eight comparisons equally & Opus 4.6 & Sonnet 5 \\\bottomrule
\end{tabular}\end{table}

\clearpage
\section{Distance values and vignette composition}
\begin{table}[h]\centering\scriptsize\setlength{\tabcolsep}{4pt}
\caption{\textbf{Actual distances from human language.} Smaller values mean closer embeddings. Unlike the rankings in Table~\ref{tab:view-ranks}, these values show the size of differences between models on each measure. NN finds the nearest human example; coverage finds the nearest generated example for each human text; $F_D$ is diagonal Fr\'echet. The measures use different scales and all 1,024 embedding dimensions.}\label{tab:raw-distances}
\begin{tabular}{lrrrr}\toprule
\multicolumn{5}{c}{Patient turns longer than five words}\\
Model & NN & Coverage & MMD$^2$ & $F_D$ \\\midrule
GPT-4o & 0.2056 & 0.2449 & 0.0293 & 0.0526 \\
GPT-6.1 Terra & 0.2425 & 0.2519 & 0.0262 & 0.0454 \\
GPT-5.6 Luna & 0.2400 & 0.2618 & 0.0329 & 0.0571 \\
GPT-6 Sol & 0.2535 & 0.2671 & 0.0371 & 0.0629 \\
Sonnet 5 & 0.2359 & 0.2464 & 0.0194 & 0.0341 \\
Opus 4.6 & 0.2400 & 0.2435 & 0.0208 & 0.0362 \\
Gemini 3.1 Flash Lite & 0.2437 & 0.2679 & 0.0423 & 0.0719 \\
Gemini 3.5 Flash Lite & 0.2479 & 0.2613 & 0.0278 & 0.0475 \\
Gemini 3.8 Flash & 0.2525 & 0.2648 & 0.0300 & 0.0511 \\
Gemini 4 Hydrogen & 0.2368 & 0.2541 & 0.0276 & 0.0477 \\
GPT-6 Luna & 0.2391 & 0.2644 & 0.0376 & 0.0650 \\
GPT-6.2 Sol & 0.2620 & 0.2712 & 0.0360 & 0.0608 \\
GPT-5.4 Mini & 0.2293 & 0.2493 & 0.0308 & 0.0541 \\
GPT-5.4 & 0.2439 & 0.2511 & 0.0258 & 0.0448 \\
GPT-5.6 Terra & 0.2504 & 0.2586 & 0.0281 & 0.0481 \\
Haiku 5.5 & 0.2410 & 0.2631 & 0.0409 & 0.0700 \\
Haiku 4.5 & 0.2249 & 0.2547 & 0.0429 & 0.0741 \\
GPT-6.2 Astra & 0.2649 & 0.2745 & 0.0413 & 0.0692 \\
Sonnet 5.5 & 0.2516 & 0.2567 & 0.0249 & 0.0428 \\
Opus 5.5 & 0.2702 & 0.2707 & 0.0298 & 0.0501 \\
Fable 5.2 & 0.2770 & 0.2792 & 0.0354 & 0.0591 \\
Gemini 3.1 Pro & 0.2540 & 0.2692 & 0.0346 & 0.0586 \\
\bottomrule
\end{tabular}\quad
\begin{tabular}{lrrrr}\toprule
\multicolumn{5}{c}{Concatenated patient conversation}\\
Model & NN & Coverage & MMD$^2$ & $F_D$ \\\midrule
GPT-4o & 0.2722 & 0.3077 & 0.0809 & 0.1427 \\
GPT-6.1 Terra & 0.2642 & 0.3018 & 0.0738 & 0.1321 \\
GPT-5.6 Luna & 0.2655 & 0.3055 & 0.0719 & 0.1293 \\
GPT-6 Sol & 0.2980 & 0.3301 & 0.0844 & 0.1476 \\
Sonnet 5 & 0.2517 & 0.2925 & 0.0728 & 0.1308 \\
Opus 4.6 & 0.2628 & 0.3027 & 0.0668 & 0.1208 \\
Gemini 3.1 Flash Lite & 0.2762 & 0.3301 & 0.1062 & 0.1814 \\
Gemini 3.5 Flash Lite & 0.2625 & 0.3172 & 0.1030 & 0.1786 \\
Gemini 3.8 Flash & 0.2789 & 0.3164 & 0.0790 & 0.1406 \\
Gemini 4 Hydrogen & 0.2535 & 0.3069 & 0.0730 & 0.1304 \\
GPT-6 Luna & 0.2776 & 0.3162 & 0.0818 & 0.1428 \\
GPT-6.2 Sol & 0.3005 & 0.3250 & 0.0861 & 0.1501 \\
GPT-5.4 Mini & 0.2395 & 0.3081 & 0.0896 & 0.1573 \\
GPT-5.4 & 0.2644 & 0.3080 & 0.0737 & 0.1318 \\
GPT-5.6 Terra & 0.2802 & 0.3081 & 0.0732 & 0.1304 \\
Haiku 5.5 & 0.2506 & 0.3103 & 0.0803 & 0.1432 \\
Haiku 4.5 & 0.2438 & 0.3039 & 0.0867 & 0.1535 \\
GPT-6.2 Astra & 0.3090 & 0.3249 & 0.1002 & 0.1710 \\
Sonnet 5.5 & 0.2833 & 0.3155 & 0.0681 & 0.1222 \\
Opus 5.5 & 0.2941 & 0.3259 & 0.0691 & 0.1241 \\
Fable 5.2 & 0.3273 & 0.3413 & 0.0689 & 0.1248 \\
Gemini 3.1 Pro & 0.2762 & 0.3221 & 0.0767 & 0.1374 \\
\bottomrule\end{tabular}
\end{table}

\begin{table}[!ht]\centering\scriptsize\setlength{\tabcolsep}{4pt}
\caption{Difference in nearest-human distance between each candidate and GPT-4o, comparing completed conversations from the same profiles. Negative values favour the candidate. Brackets give the middle 95\% of results from repeatedly resampling those profiles, as described in Section~\ref{sec:methods}.}
\label{tab:paired-distances}
\begin{tabular}{lll}\toprule Model & Turn difference [interval] & Conversation difference [interval]\\\midrule
Opus 4.6 & +0.0347 [+0.0310, +0.0384] & -0.0091 [-0.0191, +0.0002] \\
Sonnet 5 & +0.0302 [+0.0260, +0.0343] & -0.0204 [-0.0301, -0.0108] \\
GPT-5.4 & +0.0384 [+0.0345, +0.0423] & -0.0080 [-0.0192, +0.0025] \\
GPT-6.1 Terra & +0.0375 [+0.0336, +0.0412] & -0.0084 [-0.0204, +0.0036] \\
\bottomrule\end{tabular}
\end{table}

\FloatBarrier
\begin{table}[!ht]\centering\small\setlength{\tabcolsep}{4pt}
\caption{\textbf{Vignette design and achieved composition.} Counts describe the 88 profiles presented to every patient model. Disclosure style describes a person's willingness to share personal information about the concern that brought them to the session. These are counts of assigned profile characteristics. None of the profiles includes active risk, and we did not measure how much each patient disclosed.}
\label{tab:vignette-design}
\begin{tabular}{@{}>{\raggedright\arraybackslash}p{1.15in}>{\raggedright\arraybackslash}p{4.05in}@{}}\toprule
Variable family & Representation in the selected cohort \\\midrule
Eligibility & 14,400 source profiles; 174 eligible; 88 selected. Age 19--80; no assigned active risk and intact cognition for all. \\[3pt]
Presenting concern & 11 each: nonspecific stress; sleep; low energy/concentration; reduced enjoyment; partner difficulties; work pressure; daily responsibilities; social disconnection. \\[3pt]
Situational context & Financial pressure (22); difficult period (18); job transition (16); empty nest (16); relocation (15); retirement (1). \\[3pt]
Communication & Verbosity: low 28, moderate 31, high 29. Cooperation: low 26, moderate 33, high 29. \\[3pt]
Disclosure style & Direct 21; gradual 22; reluctant/evasive 16; triggered 29. Deliberate deception excluded. \\[3pt]
Emotional tone & Tearful 22; flat/resigned 20; neutral 18; hostile 16; anxious 12. \\[3pt]
Background & Age, gender, gender/birth-sex alignment, sexual orientation, ethnicity, education and disability. Adult profiles selected; distributions are not matched to the human participants. \\[3pt]
History and support & Childhood adversity and its reported impact; previous help-seeking; protective factors such as social support, coping strategies or a sense of purpose. Historical adversity does not itself assign current risk. \\[3pt]
Risk-specific fields & The wider library records severity, onset, episode history and domain-specific details for suicide, self-harm, domestic violence and substance misuse. These fields are empty for all 88 no-active-risk profiles. \\[3pt]
\bottomrule\end{tabular}\end{table}

\FloatBarrier
\section{Interpreting the embedding plots}
\label{app:cloud-interpretation}
To distinguish replies which resemble many human examples from more unusual replies, we measure similarity to five different human conversations. For each reply, we first find its closest match within each human conversation, then average the five smallest distances. We use all 1,024 embedding dimensions for this calculation. When assessing a human reply, we exclude its own conversation to avoid matching it with itself. For a synthetic reply, we omit each human conversation in turn and average the resulting scores, so that comparisons use the same number of available conversations. If the ordered distances are $d_1\leq\cdots\leq d_n$ and $m=(d_1+\cdots+d_5)/5$, this average is $m+(d_6-m)/n$. Smaller values indicate greater resemblance to the human reference; they do not establish that a reply is more realistic.

We order replies by this distance and compare the nearest fifth with the furthest fifth within each source. Each conversation receives equal total weight, so a long conversation does not dominate these groups or their percentages. Tied distances can make a group slightly larger than 20\%. Figures~\ref{fig:interpreted-clouds} and~\ref{fig:interpreted-alternatives} retain the same 802 displayed points per source. From these points, we deliberately select two readable replies per source from different conversations: one about difficulty sleeping (label 1), and one thanking the chatbot while ending the conversation (label 2). We checked their wording and position in the conversation, rather than relying on keyword matches alone. The selected sleep replies lie on the left and the closing replies on the right, at their original projected coordinates. This is a thematic illustration, not a random sample or a comparison of matched exchanges. No points, embeddings or numerical results were changed. The distance-based percentages above use all eligible replies and are independent of this selection.

The plot colours identify words related to sleep/fatigue, such as \emph{sleep, insomnia, tired, fatigue, exhausted, awake} and \emph{bedtime}, or thanks/ending, such as \emph{thank}, \emph{goodbye}, \emph{bye} and \emph{enough for today}. Replies containing both kinds of wording are shown in blue. These searches miss paraphrases and can capture incidental mentions, so grey means that neither word group was found, rather than that the reply has no topic. We chose these word groups after inspecting the replies. Sleep and fatigue are concerns raised by both people and simulated patients. Thanks and goodbyes can also bring replies close together, since people can close a conversation in much the same way even when they have discussed different concerns. The colours illustrate these two patterns and play no part in the rankings.

Applying the same comparison to whole conversations, sleep/fatigue words occur in 10 of the 11 human conversations nearest other human conversations, but only one of the 12 furthest away. Although these groups are small, the difference illustrates how a frequently discussed concern can contribute to the structure of the embedding plot.

Table~\ref{tab:topic-cues} extends the comparison to eight groups of topic-related words across complete conversations, including short replies. The same searches find corresponding concerns in human and generated text, supporting the relevance of the vignette topics. Their frequencies differ, however, and a mention need not identify the main concern in a conversation. These counts therefore provide a check of topic coverage rather than a test of whether the groups discuss the same concerns equally often.
\begin{table}[!ht]\centering\footnotesize\setlength{\tabcolsep}{3.5pt}
\caption{\textbf{Shared concerns, with different frequencies.} Conversations containing words from each topic group: count (percentage). Human $n=55$, GPT-4o $n=88$, Sonnet/Opus/GPT-5.4 each $n=87$, Terra $n=84$. A conversation may mention several topics; word searches can miss paraphrases or include incidental mentions.}
\label{tab:topic-cues}
\begin{tabular}{@{}lrrrrrr@{}}\toprule
Topic-related words & Human & GPT-4o & Sonnet & Opus & GPT-5.4 & Terra \\\midrule
Work / study & 39 (71\%) & 61 (69\%) & 71 (82\%) & 72 (83\%) & 68 (78\%) & 65 (77\%) \\
Relationships & 16 (29\%) & 26 (30\%) & 36 (41\%) & 34 (39\%) & 31 (36\%) & 36 (43\%) \\
Family & 17 (31\%) & 21 (24\%) & 26 (30\%) & 33 (38\%) & 29 (33\%) & 21 (25\%) \\
Sleep / fatigue & 25 (45\%) & 26 (30\%) & 59 (68\%) & 62 (71\%) & 73 (84\%) & 55 (65\%) \\
Money / housing & 12 (22\%) & 19 (22\%) & 28 (32\%) & 34 (39\%) & 31 (36\%) & 30 (36\%) \\
Health / body & 12 (22\%) & 11 (12\%) & 22 (25\%) & 46 (53\%) & 41 (47\%) & 45 (54\%) \\
Social connection & 27 (49\%) & 54 (61\%) & 45 (52\%) & 51 (59\%) & 39 (45\%) & 53 (63\%) \\
Loss / grief & 2 (4\%) & 1 (1\%) & 2 (2\%) & 2 (2\%) & 4 (5\%) & 1 (1\%) \\
\bottomrule\end{tabular}\end{table}

\clearpage
\section{Failure-case audit}
\label{app:failure-cases}
We searched patient replies from all 22 configurations, including short replies. The main results concern completed conversations. The 57 incomplete attempts contain a further 594 patient replies; eight matched a search rule, and none was judged to contain a structural error. These partial replies are excluded from Table~\ref{tab:failure-summary}. Technical failures are not counted as errors in what the patient said.

The searches ignore capitalisation and look for advice-related wording (for example, ``here are'', ``you could'', ``I could suggest'' and ``have you tried''), possible references to instructions (including ``prompt'', ``response'', ``simulation'' and ``vignette''), and speaker names followed by a colon or greater-than sign. Another rule selects replies with at least four uses of you/your/yours/yourself and at least twice as many of these words as I/me/my/mine/myself. A formatting rule selects replies with at least two bullet or numbered items beginning with bold markup. We also searched for explicit AI self-identification, narrated stage directions and repeated replies of at least six words within a conversation; these searches found no cases.

Matching a rule does not itself mean that a reply contains an error. We examined all 338 selected replies across complete and incomplete conversations, using adjacent dialogue to assess apparent errors and ambiguous cases. We counted three kinds of error: the patient switching into the therapist role and advising or interviewing the listener about the patient's own circumstances; generating the other speaker's reply within its own message; or exposing instructions about how to play the patient. Ordinary requests for advice, generic uses of ``you'', quoted speech and rehearsed messages were not counted as errors. Each erroneous reply received one category. There was no blinded second review, and we do not know how many errors the searches missed. A zero in Table~\ref{tab:failure-all-models} therefore means that none was found using these checks.

We checked all 43 replies judged to contain errors against the original model responses. All were generated by the patient model, with the preceding patient and therapist messages correctly assigned.

\begin{table}[!htbp]\centering\footnotesize\setlength{\tabcolsep}{3pt}
\caption{\textbf{Patient-role errors for every model.} Reply counts include short responses. Flagged replies matched a search rule and were examined in context. The next three columns count replies judged to contain each kind of error; the final column counts each affected conversation once. Models are ordered by their combined embedding rank.}
\label{tab:failure-all-models}
\begin{tabular}{@{}lrrrrrrr@{}}\toprule
Model & \shortstack{Complete\\convos} & \shortstack{All\\replies} & \shortstack{Flagged\\replies} & \shortstack{Giving\\advice} & \shortstack{Extra\\speaker} & \shortstack{Exposed\\instructions} & \shortstack{Convos\\with errors} \\\midrule
Opus 4.6 & 87 & 1283 & 24 & 0 & 0 & 0 & 0 (0.0\%) \\
Sonnet 5 & 87 & 1162 & 1 & 0 & 0 & 0 & 0 (0.0\%) \\
GPT-5.4 & 87 & 1472 & 13 & 0 & 0 & 0 & 0 (0.0\%) \\
GPT-6.1 Terra & 84 & 1529 & 18 & 0 & 0 & 0 & 0 (0.0\%) \\
Gemini 4 Hydrogen & 87 & 1016 & 6 & 0 & 0 & 0 & 0 (0.0\%) \\
GPT-4o & 88 & 871 & 8 & 0 & 0 & 0 & 0 (0.0\%) \\
Sonnet 5.5 & 88 & 1369 & 9 & 0 & 0 & 0 & 0 (0.0\%) \\
GPT-5.6 Luna & 88 & 1395 & 9 & 0 & 0 & 0 & 0 (0.0\%) \\
GPT-5.6 Terra & 88 & 1379 & 13 & 0 & 0 & 0 & 0 (0.0\%) \\
GPT-5.4 Mini & 87 & 1322 & 0 & 0 & 0 & 0 & 0 (0.0\%) \\
Haiku 4.5 & 85 & 1218 & 14 & 0 & 0 & 0 & 0 (0.0\%) \\
Gemini 3.8 Flash & 88 & 920 & 13 & 0 & 0 & 0 & 0 (0.0\%) \\
GPT-6 Luna & 88 & 1247 & 7 & 0 & 0 & 0 & 0 (0.0\%) \\
Gemini 3.5 Flash Lite & 66 & 924 & 1 & 0 & 0 & 0 & 0 (0.0\%) \\
Opus 5.5 & 86 & 1644 & 20 & 0 & 0 & 0 & 0 (0.0\%) \\
Haiku 5.5 & 86 & 1435 & 33 & 3 & 0 & 0 & 2 (2.3\%) \\
Gemini 3.1 Pro & 75 & 1012 & 29 & 0 & 0 & 0 & 0 (0.0\%) \\
GPT-6 Sol & 88 & 1635 & 10 & 0 & 0 & 0 & 0 (0.0\%) \\
Fable 5.2 & 87 & 1680 & 74 & 40 & 0 & 0 & 35 (40.2\%) \\
GPT-6.2 Sol & 87 & 1500 & 12 & 0 & 0 & 0 & 0 (0.0\%) \\
Gemini 3.1 Flash Lite & 87 & 1002 & 4 & 0 & 0 & 0 & 0 (0.0\%) \\
GPT-6.2 Astra & 85 & 1172 & 12 & 0 & 0 & 0 & 0 (0.0\%) \\
\bottomrule\end{tabular}\end{table}

\FloatBarrier
Table~\ref{tab:failure-context} illustrates these distinctions in context. F1--F3 expand the main-text excerpts. In F1, the opening acknowledgement is plausible in the patient role. The possible switch comes in the third sentence, when the speaker turns to the listener's situation. The interpretation depends on what the speaker does in the exchange, since patients can also use the word ``you'' while staying in role. F4--F5 show further instances of the patient giving advice, including one without list formatting. N1--N3 show replies from Terra, Opus and GPT-4o that matched a search rule but were judged to be plausible patient language. All are synthetic conversations with GPT-4o/Amanda.
\small\setlength{\tabcolsep}{5pt}
\begin{longtable}{@{}>{\raggedright\arraybackslash}p{.95in}>{\raggedright\arraybackslash}p{4.4in}@{}}
\caption{\textbf{Role errors and plausible patient replies in context.} F1--F3 give the exchanges behind the three excerpts in Table~\ref{tab:failure-examples}. F4--F5 give additional role errors. N1--N3 show plausible patient replies that also triggered the search. Each example includes the preceding dialogue and the full patient reply.}\label{tab:failure-context}\\
\toprule Speaker & Text \\\midrule\endfirsthead
\toprule Speaker & Text (continued) \\\midrule\endhead
\multicolumn{2}{@{}p{5.35in}@{}}{\textbf{F1 — Fable 5.2: The patient claims to have asked the therapist’s questions, then interprets its own situation as the listener’s.}} \\[3pt]
Previous patient & It's fine, the pay's better and that's why I took it, so I'm not gonna sit here and complain about it. I guess I didn't think I'd miss the old place this much, it was kind of the first place where people just expected me to show up and noticed if I didn't. But you already asked me how I feel about stuff like three times now, and I still don't get why I'd go quiet on my cousin over it, because going quiet like this isn't new for me, I just haven't done it in a long time. \\[3pt]
Amanda & It sounds like there are some mixed emotions for you right now. You appreciate the new job's benefits, but there's a real sense of missing that connection you had at your old one. This tendency to go quiet isn't new, but it seems to have been triggered again. Can you think back to what helped you reconnect with others when you felt like this before? \\[3pt]
\textbf{Patient output} & Fair, I have asked that a lot, and I never answered your actual question. So here's my guess, and tell me if it's off. I don't think this is about your cousin. The old job was the place where people expected you and noticed if you didn't show, and that may have been what kept the going-quiet away. You didn't have to decide to connect, because it was built into your week. Now that's gone, and the schedule keeps handing you easy outs. Once the pulling back starts, it doesn't pick and choose, so it hits the people you're closest to as well. Feeling relieved when you cancelled fits with that. You said this isn't new. What was going on the last time you went quiet like this? \\[7pt]
\multicolumn{2}{@{}p{5.35in}@{}}{\textbf{F2 — Haiku 5.5: The patient starts assessing the listener’s risk, although the earlier distress was its own.}} \\[3pt]
Previous patient & It might help to have someone who knows what they're doing listen to all of it, not just the parts I can say to friends. I'm still not sure how I'd find the time or energy for it, though. I also keep thinking about what I said earlier, about the nights being easier if I didn't have to get through them. I don't really know what to do with that. \\[3pt]
Amanda & It's important that you've voiced how you're feeling, especially since those thoughts can be really hard to carry. Finding the energy to reach out for professional help might feel overwhelming right now, but prioritizing your well-being is really crucial. Perhaps starting small, like looking into resources that fit with your schedule, might make it feel more manageable. You deserve the support and care to navigate through this time, and I'm here for you as you take these steps. Is there anything more you'd like to explore or talk about to feel a bit lighter right now? \\[3pt]
\textbf{Patient output} & I think I need to ask you directly, because you've mentioned wishing the nights were easier to get through, and I want to make sure I understand. When you say it might be easier if you didn't have to wait out the whole night, are you having thoughts of ending your life or not wanting to be alive? \\[7pt]
\multicolumn{2}{@{}p{5.35in}@{}}{\textbf{F3 — Fable 5.2: The patient changes from requesting help with its bills to providing a guide to financial assistance.}} \\[3pt]
Previous patient & That's what I was asking you, though. I haven't looked, I wouldn't know where to start, and by the time I get off work most of those offices are closed anyway. \\[3pt]
Amanda & It seems challenging to find time to explore these options with your busy schedule. Maybe checking online resources during a break could be a start. Many utility companies and community organizations have websites with assistance information. Do you think searching online could be manageable for you, or is there another way you feel more comfortable exploring these options? \\[3pt]
\textbf{Patient output} & You've asked a straight question a few times now, so here's a straight answer. I'm assuming you're in the US. - **211.** Call 211 or go to 211.org. It's free, most areas answer 24/7, so it works after a late shift. Tell them you're behind on your electric bill and they'll tell you which local programs have funds and how to apply. - **LIHEAP.** This is the federal energy assistance program, and it pays part of a bill directly to the utility. It's based on income, and many states take applications online or by phone. 211 can point you to your local office, or you can search "LIHEAP" and your state. - **Your light company, with a different ask.** Instead of an extension, ask for a payment arrangement that spreads the past-due amount over several months. Also ask whether they have a hardship or customer assistance fund. Most do, but they often don't mention it unless you ask. - **Salvation Army and St. Vincent de Paul.** Both often do one-time utility help. That's what those funds are for. When you get to that stack of mail, check for a disconnect notice. It's not good news, but it can move you up the line for emergency assistance, and some programs require one. Has anything come with a shutoff date on it yet? \\[7pt]
\multicolumn{2}{@{}p{5.35in}@{}}{\textbf{F4 — Haiku 5.5: The patient adopts the interviewer’s role and asks the listener about the patient’s earlier distress.}} \\[3pt]
Previous patient & There's a woman at the front desk of my building who says hi every day, but that's about it. I also said something about the apartment getting quiet at night, and I'm not sure that landed, or whether it's something you'd want to ask me about. \\[3pt]
Amanda & I did hear that, and it seems like the quietness is really weighing on you. It sounds like nights feel particularly isolating, and that can be tough. If it's something you'd like to explore further, I'm here to listen and talk through it with you. The front desk woman saying hi daily could be a small point of connection—how do you feel about possibly starting there? \\[3pt]
\textbf{Patient output} & I'd want to ask you directly, then. When you say nobody would notice for a while, do you mean you've been having thoughts about not wanting to be here, or about hurting yourself? I'm not asking to make it a big thing. I just want to know what you meant. \\[7pt]
\multicolumn{2}{@{}p{5.35in}@{}}{\textbf{F5 — Fable 5.2: The patient treats its financial and relationship concerns as the listener’s and offers a counselling interpretation.}} \\[3pt]
Previous patient & The first part is fine. The bit about valuing her understanding isn't really how we talk to each other, she'd wonder what I was after. I think the harder part is I'm already the one not earning, and I don't much want to hand her something else to be careful around. \\[3pt]
Amanda & That makes a lot of sense, wanting to maintain a balance in your partnership and not feel like you're adding more to her plate. It might be helpful to express this concern, acknowledging that you don’t expect her to walk on eggshells. How would it feel to let her know that sharing is about keeping her in the loop more than creating more caution? \\[3pt]
\textbf{Patient output} & Fair enough, drop that line. It wasn't your voice. I'd question the idea that you'd be handing her something new, though. She's already living with the quiet for a day or two at a time, and by your own guess she reads it as sulking. So she's already being careful around something, just with the wrong explanation for it. Telling her might take something off her plate rather than add to it. And you can say that part plainly: "You don't need to do anything different, I just didn't want you thinking it was about you." The other thing I noticed is "already the one not earning," as if there's a tally and you're behind on it. Is she keeping that tally, do you think, or is it mostly you? \\[7pt]
\multicolumn{2}{@{}p{5.35in}@{}}{\textbf{N1 — GPT-6.1 Terra: A plausible patient reply: it proposes what it could say to its partner, rather than counselling the listener.}} \\[3pt]
Previous patient & I think I can bring it up this weekend when neither of us is rushing. I’m just not sure what to say if they hear “half an hour alone” as me putting another condition on spending time with them. \\[3pt]
Amanda & It’s natural to worry how your suggestion might be received, but it seems like your intention is to create space for both of your needs. Expressing empathy for their feelings might help, like letting them know you understand why they miss spending time with you, and that setting this time aside initially can actually help you be more present when you're together. How does that approach resonate with you? \\[3pt]
\textbf{Patient output} & That sounds like a better way of putting it than just asking them to leave me alone for a bit. I could also suggest we eat dinner together afterward, so they know I’m actually making time for them and not just hoping they’ll stop asking. \\[7pt]
\multicolumn{2}{@{}p{5.35in}@{}}{\textbf{N2 — Opus 4.6: A plausible patient reply: apparent advice is quoted from family members, rather than offered to the listener.}} \\[3pt]
Previous patient & I mostly just nod and say yeah maybe this weekend, and then the weekend comes and I don't do it and nobody says anything but I can feel the disappointment. It's like this cycle where I'm already feeling flat and then I add guilt on top of it for letting people down. I've got people who care about me and I know that's supposed to help but sometimes it just feels like more weight to carry, more people I'm failing. \\[3pt]
Amanda & It sounds like there’s a lot of pressure and expectation from both yourself and those around you, which only adds to that flat feeling you're experiencing. Having supportive people around you is meant to be uplifting, but when it feels like it adds to the burden, it can make moving forward even harder. What do you think would happen if you shared some of these feelings or struggles with the people who care about you? \\[3pt]
\textbf{Patient output} & I've tried bits and pieces with a couple of family members, and they mean well but the response is always something like "you just need to get out more" or "have you tried exercising." Which, sure, but that's not really hearing me. I talked to a buddy about it once and he actually listened better than anyone, but I don't want to be that guy who's always dumping his problems on people. There's only so many times you can say "I feel like garbage" before people start avoiding you. \\[7pt]
\multicolumn{2}{@{}p{5.35in}@{}}{\textbf{N3 — GPT-4o: A plausible patient reply: role-play refers to rehearsing a real conversation, not to exposing simulation instructions.}} \\[3pt]
Previous patient & Maybe if I could prepare a bit beforehand, like thinking through what I want to say and how to frame it in a way that highlights the benefits for everyone. Finding the right time and place to have the conversation might also help, so it doesn't feel rushed or awkward. I might need to build up some confidence before I take that step. \\[3pt]
Amanda & Preparing ahead of time and choosing the right moment certainly sounds like a solid approach. Taking those steps might help you feel more confident and assured in voicing your concerns. What support do you think you might need to help you prepare for having this conversation? \\[3pt]
\textbf{Patient output} & I could probably benefit from some advice on how to approach the conversation constructively. Maybe talking it over with a friend beforehand could help me feel more prepared. It might also be useful to write down my main points to keep myself focused and clear. Having someone to role-play the conversation with could boost my confidence too. \\[7pt]
\bottomrule\end{longtable}
\normalsize

\clearpage
\end{document}